\documentclass{article}
\usepackage{iclr2027_conference,times}
\iclrfinalcopy
\AtBeginDocument{\lhead{Published as a conference paper at ICLR 2027}}
\usepackage[utf8]{inputenc}
\usepackage[T1]{fontenc}
\usepackage{amsmath, amssymb, enumitem}
\usepackage{url}
\usepackage{graphicx}
\graphicspath{{figs/}{./}}
\usepackage{amsthm}
\usepackage{float}
\newtheorem{proposition}{Proposition}
\newtheorem{lemma}{Lemma}
\newtheorem{corollary}{Corollary}
\theoremstyle{remark}
\newtheorem{remark}{Remark}
\setlist[itemize]{itemsep=1pt, topsep=2pt}
\newcommand{\norm}[1]{\lVert #1 \rVert}
\newcommand{\M}{\mathcal{M}}

\title{Stability of deep test-time-training memories: divergence and silent collapse}

\author{Joseph L\'eger$^{1,2}$ \And Amaury Planquart$^{3,4}$ \And Lai Xing Ng$^{2}$ \And Joo Hwee Lim$^{2}$ \AND Christophe Jouffrais$^{5}$ \And Benoit R Cottereau$^{6}$ \And Qianli Xu$^{2}$ \AND $^{1}$CentraleSup\'elec, France \quad $^{2}$A*STAR, Singapore \quad $^{3}$\'Ecole Polytechnique, France \AND $^{4}$IPAL, CNRS, A*STAR, Singapore \quad $^{5}$CNRS, IPAL \quad $^{6}$CNRS, France}

\makeatletter
\renewcommand\paragraph{\@startsection{paragraph}{4}{\z@}{1.2ex \@plus .4ex}{-1em}{\normalsize\bfseries}}
\makeatother

\usepackage{booktabs}
\graphicspath{{figs/}{../soumission_C/figs/}{./}}

\begin{document}
\maketitle
\begin{abstract}
Test-time-training memories, popularised by Titans~\citep{behrouz2024titans} and ATLAS~\citep{behrouz2025atlas}, store the past in the weights of a small neural network. This network keeps learning while the model reads the input sequence: each new token triggers a gradient step on the network's prediction error. The memory thus updates at a fixed cost, regardless of the context length. The mechanism is fragile. The memory is a network continuously rewritten by the data it must retain, and several works report instabilities. Yet no stability condition has been established for a memory that is itself a deep network. We study this stability on two independent implementations, ours and the most widely used open implementation. We find two ways in which these memories fail. The first is divergence. The error on which the memory learns, its inner loss, has a curvature that depends on the memory's weights themselves. When the weights grow, the curvature grows, the next gradient step makes them grow further, and they tend to infinity within a single forward pass. A simple design rule prevents it: bound the size of each write and keep a positive forgetting rate. Orthogonalising the write without bounding its size is not enough. The second is collapse. The memory stays finite but loses its diversity: almost all its writes end up pointing in the same direction, and the state uses only a small part of its dimensions. This collapse is learned during training, and the model's prediction loss barely moves while it happens. Collapse has a cost: after a long stream, a collapsed memory stores fewer key-value pairs than a healthy memory. The prediction loss signals neither divergence nor collapse. The rank of the memory state does signal collapse, at the cost of one singular value decomposition.
\end{abstract}

\section{Introduction}\label{sec:intro}

A language or video model is limited by how much of the past it can use. A transformer keeps each token in an attention cache that grows with the context. The total reading cost is quadratic in the context length. This is prohibitive for long documents, hours of video, or an agent that must remember a long interaction.

Test-time-training memories take another path. Instead of storing the past as is, they compress it into the weights of a small network that keeps learning while the model runs. Each new token triggers a gradient step in this network. The memory updates at each token, and its size stays constant. This is the idea of Titans \citep{behrouz2024titans} and ATLAS \citep{behrouz2025atlas}. It extends the fast-weight memories of linear attention \citep{katharopoulos2020transformers, schlag2021linear}, where the fast weights are those that change while the model reads the sequence, as opposed to the weights fixed by training. This idea has opened an active line of work \citep{behrouz2026miras, vonoswald2026mesanet, li2026tnt, zhang2026lact}.

Such a memory is a network whose weights are modified by each token it must retain. Its stability is a problem in practice. \citet{park2025videotitans} report deep memories that do not converge. Likewise, \citet{vonoswald2026mesanet} modify their training to avoid numerical divergences. \citet{tandon2025e2e} observe gradient explosions at long context. The open implementation of \citet{wang2025titanspytorch}, which we call the community implementation, is the most widely used. It adds three stabilisations to the published rule: a normalisation of keys and queries, a cap on the step, and a spectral normalisation of the writes. It still reaches non-finite states in our experiments: at a doubled learning rate, 8 of its 12 memories diverge (Appendix~\ref{app:external}). Yet no paper gives a condition under which a deep memory stays stable.

When does the memory update stay bounded? And once bounded, does the memory stay healthy, or can it degrade unnoticed? We answer the first with an analysis and a design rule. We answer the second by showing a learned collapse, by identifying its cause on our testbed, and by measuring what it costs.

This work does not aim at performance. It studies a family of write rules. A write rule turns the accumulated gradients into a change of the memory weights. The models are small. This makes it possible to train many seeds, to replay each write and to modify one component of the model at a time in order to test a causal hypothesis. The collapse is reproduced on a second implementation, independent of ours; divergence appears there too (Appendix~\ref{app:external}). The limitations are discussed in Section 6.

\paragraph{Contributions.}

\begin{enumerate}[nosep]
\item Divergence comes from the norm of the writes, not from their direction. The curvature of the error on which the memory learns grows with its weights. Each write therefore enlarges the next, and no step fixed in advance guarantees stability along the whole trajectory. We show that bounding each write and keeping a positive forgetting rate cuts this loop.
\item Collapse is learned during training. The memory stays finite, but its writes end up all pointing in the same direction. On our testbed, collapse acts through the momentum of the writes, which a learned gate controls: training drives this gate to zero, and each write is left with a single direction. We also show that a collapsed memory stores fewer key-value pairs than a healthy memory.
\item The training loss signals neither divergence nor collapse. The rank of the memory state signals collapse, at the cost of one singular value decomposition. A storage test measures what collapse costs.
\end{enumerate}

\section{Background}\label{sec:background}

\subsection{The memory and its write rules}\label{sec:rules}

This subsection recalls the Titans memory of \citet{behrouz2024titans}: the model, the recurrence (1) and its gates are theirs. Ours are the write rules of Table 1, except the raw rule and the orthogonalisation, borrowed from ATLAS and from Muon.

The memory is a two-layer network $M_W$(k) = $W_{2}$ $\sigma$($W_{1}$ k). The activation $\sigma$ is SiLU on our testbed and GELU on the community implementation; both are unbounded, which will matter in Section 3.2. Its weights W = ($W_{1}$, $W_{2}$) change while the model reads the sequence: they are called fast weights. Learned projections transform each token into a key $k_t$, a value $v_t$ and a query $q_t$; the keys are normalised, $\lVert k_t\rVert$ = 1. The memory must return the value $v_t$ when presented with the key $k_t$. Its inner loss is $\ell _t$(W) = $\lVert M_W(k_t)  -  v_t\rVert^{2}$. It learns online, token after token, through the Titans recurrence:

\begin{equation}
\label{eq:update}
S_t \;=\; \eta_t S_{t-1} \;-\; \textstyle\sum_j g_j,
\qquad
W_t \;=\; (1-\alpha_t)W_{t-1} \;+\; U_t.
\end{equation}

Here t indexes the tokens. The $g_j$ are the gradients of the inner loss, one per token, and the sum runs over the tokens written at once: one token on our testbed, which writes at every token, and four on the community implementation. These gradients are computed at the weights held at the start of the current chunk, a block of 8 tokens on our testbed and of 128 on the community implementation. The first line accumulates the gradients in a buffer $S_t$, with a factor $\eta _t$ that keeps a share of the previous buffer: this is momentum. The second line updates the weights. It first erases a fraction $\alpha _t$ of the old content (this is forgetting), then adds the write $U_t$, computed from the buffer. Three small learned networks, the gates, read the current token and set the momentum $\eta _t$ $\in$ [0, 1), the forgetting $\alpha _t$ $\in$ [0, 1] and the step $\theta _t$ $\ge$ 0. The step does not appear in (1): it enters the write $U_t$, whose size it sets (Table 1). On our testbed, the step $\theta _t$ is the product of a learned gate and a constant, the step scale $\theta$, which we vary in Section 5.1. The output of the memory is $M_W$($q_t$); the rest of the model normalises it, multiplies it by a learned gate, then adds it to the residual stream.

We fix the recurrence (1) and vary the write, that is, the function that maps the buffer $S_t$ to the update $U_t$. Table 1 gives the four rules we study. The raw rule writes the buffer as is, multiplied by the step. The unit and usq rules orthogonalise the buffer: they replace $S_t$ by the nearest orthogonal matrix, all of whose singular values equal one. The unit rule writes this matrix multiplied by the step. The usq rule additionally multiplies it by a factor that grows with the size of the buffer. The rawdir rule keeps the raw direction of the buffer with the size of usq; it serves as a control. The norms $\lVert S_t\rVert$ are Frobenius norms.

\begin{table}[t]\centering\caption{\textbf{The write rules.} $\psi_c(r) = (2/\pi)\,\arctan(\pi r / 2c)$ is a saturation function with values in [0, 1). NS(S) is the orthogonalised matrix obtained from S by the Newton-Schulz iteration, borrowed from the Muon optimiser \citep{jordan2024muon}.}\small\begin{tabular}{p{0.272\linewidth}p{0.221\linewidth}p{0.315\linewidth}p{0.051\linewidth}}\toprule
Rule & Write $U_t$ & Size of the write & Name\\
\midrule
raw (Titans) & $\theta _t$ $S_t$ & unbounded & raw\\
orthogonalised & $\theta _t$ NS($S_t$) & at most 1.2 $\theta _t$ in spectral norm & unit\\
orthogonalised, coupled & $\theta _t$ $\psi _c$($\lVert S_t\rVert$) NS($S_t$) & at most 1.2 $\theta _t$, and grows with $\lVert S_t\rVert$ & usq\\
raw direction, coupled (control) & $\theta _t$ $\psi _c$($\lVert S_t\rVert$) $S_t$ / $\lVert S_t\rVert$ & at most $\theta _t$ in Frobenius norm & rawdir\\
\bottomrule\end{tabular}\end{table}

The factor 1.2 comes from the Newton-Schulz iteration, which brings the singular values close to 1 but not exactly: its polynomial peaks at 1.2. For the usq rule, c is not a bound but the scale that couples the size of the write to that of the buffer. The raw rule differs from Titans on one point: Titans applies the step to each gradient before the accumulation, we apply it to the buffer after; the two coincide at constant step.

\subsection{Stability of recurrent systems}\label{sec:recurrent}

A recurrent network keeps a state $h_t$, a vector that summarises the sequence read so far. Its transition is $h_{t+1}$ = $\sigma$(A $h_t$ + B $x_t$), with weights A and B fixed during reading. The network is stable when a small error on the state fades over the steps instead of growing. With $\sigma$ = tanh, the state stays bounded in all cases. Outside its stability region, the network oscillates or becomes chaotic, but the computation of the state along the sequence, the forward pass, does not explode. Only the backpropagated gradients explode \citep{bengio1994longterm, pascanu2013difficulty}. With $\sigma$ linear or ReLU, the state can grow, but at most exponentially, at a rate fixed by A.

The recurrent network is a first reference point. The second is the adaptive filter, a system that learns its weights online, like our memory. The LMS filter (least mean squares; Widrow and Hoff, 1960) learns a weight vector by gradient descent from an input x. The filter is stable as long as its step stays below 2/$\lVert x\rVert^{2}$. This threshold drops when the input grows. Its normalised version, the NLMS (Nagumo and Noda, 1967), therefore divides the step by $\lVert x\rVert^{2}$, and the threshold no longer depends on the input.

In both systems, a small error on the state is amplified by a factor fixed by the weights or by the input, never by the state itself. The memory we study leaves this setting. Its state is not a vector of activations but a matrix of weights. Its transition is not a multiplication by fixed weights but a gradient step, and the curvature of this step depends on the matrix itself. Section 3 shows what this changes.

\subsection{Related work}\label{sec:related}

Writing into fast weights by gradient descent is an old idea \citep{schmidhuber1992fast}. It came back through the interpretation of linear attention as a fast-weight memory \citep{schlag2021linear}, then through test-time training \citep{sun2020ttt, sun2024ttt}. The work of \citet{vonoswald2023transformers} showed that attention itself can perform gradient descent on the context data, which links attention to test-time training. Titans added the gated update of equation (1). ATLAS added the orthogonalised write, taken from the Muon optimiser. MIRAS \citep{behrouz2026miras} rewrites the whole family as online optimisation: at each token, the memory minimises its error plus a term that holds it close to its previous state.

Stability is understood for linear memories. Their state is multiplied at each token by a matrix known in advance; it suffices to keep the eigenvalues of this matrix below one in modulus, and stability is guaranteed by construction \citep{orvieto2023lru, yang2024deltanet, liu2024longhorn, siems2025deltaproduct}. Preconditioned DeltaNet \citep{tumma2026pdn} gives a rigorous treatment of this case, but does not cover the Titans and ATLAS family, whose update depends on the state in a non-linear way. For this deep case, we found no published stability condition (Appendix~\ref{app:rw}). The closest work is \citet{tang2026modular}, compared with ours in Section 3.1.

A state that concentrates on a few directions has been observed elsewhere: token representations lose their rank with depth in an attention stack without dense layers \citep{dong2021rank}, and the state of recurrent networks collapses at long context \citep{chen2024stuffed}. For linear attention, \citet{nazari2026rank} show that a reduced-rank state returns the stored values less well. In our case, the object that collapses is a weight matrix written at test time, and the model's own training learns gates that keep it collapsed. Finally, \citet{arora2023zoology} showed that associative recall must be measured separately from perplexity, which masks it; our measurements in Section 4 follow this idea.

\section{Theory: three hypotheses}\label{sec:theory}

\subsection{The stability region of the linear case}\label{sec:linear}

We start from the simplest case. The inner loss is quadratic, with Hessian H, its curvature matrix. The gates $\theta$, $\eta$, $\alpha$ are constant. The write is $U_t$ = $\theta$ $S_t$. The recurrence (1) is then linear, and its stability follows from the eigenvalues of H.

\begin{proposition}[quadratic stability with momentum and forgetting]
\label{prop:region}
Let the inner loss be quadratic with Hessian $H \succeq 0$, and
use the linear write $U_t=\theta S_t$ with gradients taken at the current weights, and
freeze the gates at constants $\theta > 0$, $\eta \in [0, 1)$,
$\alpha \in [0, 1]$. The inner iteration is asymptotically stable if
and only if every eigenvalue $\lambda$ of $H$ satisfies
\[
-\alpha(1-\eta) \;<\; \theta\lambda \;<\; (1+\eta)(2-\alpha).
\]
For $\theta > 0$ and $H \succeq 0$ the left inequality binds only at
$\alpha = 0$, where a zero eigenvalue is marginally, not
asymptotically, stable.
\end{proposition}

This result is classical. At $\eta$ = $\alpha$ = 0, it recovers the condition $\theta\lambda$ < 2 of gradient descent. With $\eta$ alone, it is the condition of momentum LMS (Roy and Shynk, 1990). With $\alpha$ alone, it is that of leaky LMS. \citet{tang2026modular} study a one-layer memory, without momentum or forgetting. Their condition, $\theta \lambda _{\mathrm{max}}$(H) < 2, is the corner $\eta$ = $\alpha$ = 0 of Proposition~\ref{prop:region}. They assume a fixed curvature. The next section shows that the curvature is not fixed.

\subsection{The loop: a curvature that depends on the state}\label{sec:loop}

Curvature measures how much the loss reacts to a small change in the weights. The larger it is, the more the same gradient step moves the memory. For a linear memory $M_W$(k) = W k, the curvature is fixed: its largest value is 2$\lVert k\rVert^{2}$, and the normalisation of the keys sets it once and for all. For the two-layer memory, let h = $\sigma$($W_{1}$ k) denote the hidden activation. We use the Gauss-Newton curvature of each layer. It is a standard approximation of the curvature, exact when the loss is zero. For the two layers,

\begin{equation}
\label{eq:gn}
\lambda_{\max}\big(H^{(W_2)}\big) = 2\,\norm{h}^2,
\qquad
\lambda_{\max}\big(H^{(W_1)}\big) \;\le\;
2\,\norm{k}^2\, \norm{W_2\,\mathrm{diag}\,\sigma'}_2^2
\end{equation}

The curvature of layer $W_{2}$ is proportional to $\lVert h\rVert^{2}$. That of layer $W_{1}$ is bounded by a multiple of $\lVert W_{2}\rVert^{2}$. Now h and $W_{2}$ change at each write, and nothing normalises them. Let us see what this does to a small error on the state. From one write to the next, it is multiplied by the matrix (1 $-$ $\alpha$) I $-$ $\theta$ H($W_t$), and H($W_t$) grows as the square of the norm of the weights. The amplification factor therefore depends on the state, whereas it was fixed in the systems of Section 2.2. Two consequences follow. The memory returns to its equilibrium only if it starts close enough: beyond a certain size of the state, each write moves it away instead of bringing it closer. Beyond this size, the growth is faster than exponential. A one-dimensional example shows this. Gradient descent on $x^{4}$/4 reads x $\leftarrow$ x(1 $-$ $\theta x^{2}$). The points that satisfy |x| < $\sqrt{}$(2/$\theta$) return towards the origin; the others move away from it. Far from the origin, x is multiplied by about $\theta x^{2}$ at each step, so log|x| triples.

\begin{equation}
\label{eq:loop}
\norm{W_t}\uparrow
\;\longrightarrow\;
\lambda_{\max}\big(H_{\mathrm{GN}}(W_t)\big)\uparrow
\;\longrightarrow\;
\norm{\nabla\ell}\uparrow
\;\longrightarrow\;
\norm{W_{t+1}}\uparrow.
\end{equation}

A threshold on the step scale $\theta$ therefore holds only at the state where it was computed. When the state grows, the curvature grows, and the same step becomes too large. No step fixed in advance guarantees stability along the whole trajectory. Moreover, exceeding the local threshold does not by itself cause divergence: in ordinary gradient descent, the iteration can exceed this threshold and stabilise by itself \citep{cohen2021edge}. Theory alone therefore does not settle the question; one has to check whether the loop occurs. Hence our first hypothesis.

\paragraph{Hypothesis H1.} Under the raw rule $U_t$ = $\theta$ $S_t$, there exists a step threshold above which the memory becomes non-finite within a single forward pass; we then say that the run dies. Before death, the norm of the state grows from chunk to chunk at an accelerating rate. Below the threshold, the runs survive.

\subsection{The design rule}\label{sec:design}

The loop (3) closes only through its last arrow: a larger gradient gives a larger write. Bounding the size of the write cuts this arrow, and with it the loop. A floor on forgetting is also needed; otherwise bounded writes accumulate without limit.

\begin{lemma}[worst case: the reachable ball]
\label{lem:ball}
Let $W_t = (1-\alpha_t)\, W_{t-1} + U_t$ with $\norm{U_t}_F \le b$
and $0<\alpha\le\alpha_t\le1$. Then for every $t$
\[
\norm{W_t}_F \;\le\; (1-\alpha)^t \norm{W_0}_F
  \;+\; \frac{b}{\alpha}\Big(1 - (1-\alpha)^t\Big)
\;\le\; \max\big\{\norm{W_0}_F,\; b/\alpha\big\},
\]
and the asymptotic bound $b/\alpha$ is attained by aligned writes
($U_t \equiv b\,V$, $\alpha_t \equiv \alpha$).
\end{lemma}

In words, the lemma says the following. Each write adds at most b to the norm of the weights. Forgetting removes at least a fraction $\alpha$ of the norm. The two balance at b/$\alpha$, and the norm of the weights never exceeds the larger of the two numbers $\lVert W_{0}\rVert$ and b/$\alpha$. The lemma concerns the true memory, without quadratic approximation, and requires no small step. It holds for any gradients. Orthogonalisation alone is not enough: the matrix NS(S) is bounded by construction, but the rule that multiplies it back by the buffer magnitude $\lVert S\rVert$ is not bounded. It is the size of the write that matters, not its direction. A numerical threshold on the step follows from the lemma and from equation (2) (Corollary~\ref{cor:admissible}, Appendix~\ref{app:proofs}). It underestimates the admissible step by a factor of ten to one hundred on our models; we use it as a diagnostic, not as a recipe.

\paragraph{Hypothesis H1'.} Every rule with a bounded write remains finite on all our replays, regardless of the learned step. The raw rule, and the orthogonalised rule with the buffer magnitude restored, do not remain finite above their respective thresholds.

\subsection{The rank of the writes}\label{sec:rank}

\paragraph{Rank.} We measure the diversity of a matrix by its participation ratio, pr(W) = ($\sum _i$ $s_i^{2}$)\textsuperscript{2} / $\sum _i$ $s_i^{4}$, where the $s_i$ are its singular values. It is an effective number of directions that carry its energy. A matrix in which a single direction carries all the energy has a pr of 1. A matrix in which d directions carry the same energy has a pr of d. A low pr does not mean that the matrix is of low rank in the exact sense: it means that a few directions dominate all the others. We compute it on the state of the memory and on each write; the figures write it $r_{\mathrm{eff}}$ when it is computed on a write. In what follows, ``state rank'' denotes this participation ratio; when we mean the exact rank, we say so.

A bounded memory can still lose its diversity. A simple fact bounds the rank of a write. The gradient of the inner loss with respect to $W_{2}$ is the outer product of the error and the hidden activation: a column times a row, hence a rank-one matrix. The same holds for $W_{1}$. The buffer S sums these gradients with weights that are powers of $\eta$; in practice it contains about 1/(1 $-$ $\eta$) of them. The rank of a write is therefore at most the number of gradients that S contains, and orthogonalisation does not change it. Orthogonalisation does change the spectrum, though: NS(S) has all its singular values equal, so under unit and usq the participation ratio of a write is equal to its rank. Without orthogonalisation, a sum of gradients can have a high rank and a low participation ratio, if one direction dominates (Appendix~\ref{app:divergence}). On our testbed, a write without momentum contains a single gradient: it is of rank one.

\paragraph{Hypothesis H2.} The diversity of the writes is controlled by the momentum. At $\eta$ close to zero, each write is of rank one. Setting $\eta$ back to a high value, on the same memory, restores the diversity of the writes.

\section{Experimental protocol}\label{sec:setting}

This protocol tests the three hypotheses of Section 3. H1 and H1' need the same model trained under each rule at several step scales, and its state followed write by write (step ladder, Section 5.1; replay). H2 needs frozen checkpoints along training, a measure of diversity and the exchange of one component between two models (participation ratio; hybrids, Section 5.2). The cost of collapse needs a measure of storage that bypasses the rest of the model (storage test).

\paragraph{Two platforms.} The first is our testbed: a small video world model trained on the egocentric video dataset EgoLife~\citep{egolife2025}. The frames are reduced to latents of dimension 128 by PCA. It has 0.5 million parameters. Its memory has two layers of 128 $\times$ 128, so its participation ratio (Section 3.4) is at most 128 per matrix. Training lasts 10,000 steps, and 30,000 steps for three control runs. Its small size makes it possible to train hundreds of models, with 2 to 8 seeds per configuration.

The second is the community implementation of \citet{wang2025titanspytorch}, to our knowledge the most widely used. It is trained on enwik8 character modelling and has 20.3 million parameters; its memory has four layers, the first of them 128 $\times$ 128. Training lasts 4,000 steps, with three seeds. The code, the data and the implementation choices are not ours. This is what makes it a useful independent check.

Compared models have equal training budgets. Absolute losses are far from converged (Section 6).

\paragraph{Replay.} Several measurements replay a stream, that is, a sequence of 64-token clips read one after the other, without resetting the memory. The trained model is frozen: its slow weights, those fixed by training, no longer change. Only the memory changes, write after write. We then record the state of the memory and each write, which makes it possible to examine them one by one. The replays in the main text have 480 or 800 writes. The attention window of the testbed is 20 tokens.

\paragraph{Storage after a stream.} This measurement answers another question: how much a memory can still store after reading a long stream. We replay a real stream of 100 clips, that is, 6,400 tokens, and then write N pairs into the memory using its learned gates; N is 64 in the main text and 16 in the appendix. Each pair associates the key of one token with the value of another token, drawn at random. No learned mapping can therefore predict the value from the key; only the memory can retain it. We then present each key to the memory and check whether its output is closer to the right value than to the N $-$ 1 others. Finally, we subtract the score of a memory that received other pairs: this removes what the memory gets right without having seen the pair. What remains is the content specific to each memory.

\section{Experiments}\label{sec:exp}

\subsection{Divergence: test of H1 and H1'}\label{sec:divergence}

\paragraph{The loop, observed.} We train the model with the raw rule for 1,500 training steps, at seven values of the step scale $\theta$, our step ladder: 0.005, 0.01, 0.02, 0.03, 0.05, 0.08 and 0.12, with three seeds each and five at $\theta$ = 0.03. At the three largest rungs, all runs diverge, 9 out of 9. At $\theta$ = 0.03, 4 runs out of 5 die; at 0.02, 1 out of 3; at 0.01 and below, none. The threshold therefore lies between 0.01 and 0.03. At the top three rungs, death occurs during the first or second sequence the model reads, before training has had time to act.

\begin{figure}[t]\centering\includegraphics[width=0.86\linewidth]{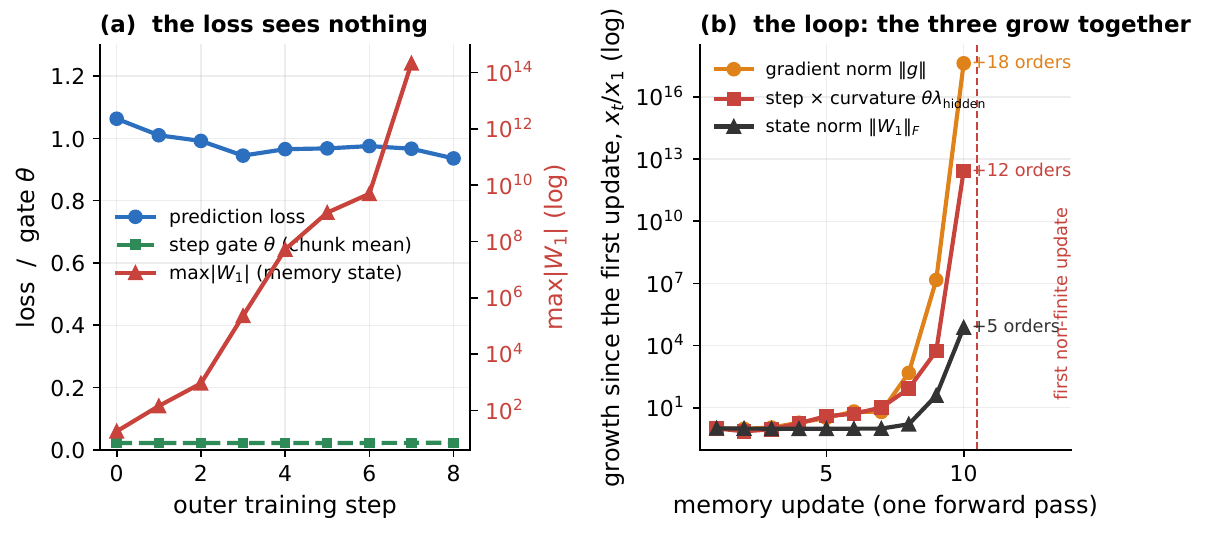}\caption{\textbf{The loop, observed} (raw rule). \emph{(a)} The prediction loss stays flat while $\max|W_1|$ gains thirteen orders of magnitude; the run dies at step 8 ($\theta = 0.03$). \emph{(b)} The fatal pass ($\theta = 0.12$): gradient, curvature and weight norm rise together over ten updates, then the state becomes non-finite.}\label{fig:loop}\end{figure}

Figure~\ref{fig:loop} shows the loop. Panel (a) follows one run during training. The prediction loss and the step gate stay flat, while the memory weights gain thirteen orders of magnitude, from 18 to 2$\cdot10^{14}$; the run dies at training step 8. The loss sees nothing because, as Section 2.1 described, the rest of the model normalises the output of the memory and multiplies it by a sigmoid gate before using it: an internal state that diverges never reaches the loss. Panel (b) zooms into the fatal pass of another run. The three quantities of the loop (3) rise together, chunk after chunk: the gradient by $10^{17.6}$, the curvature by $10^{12.4}$, the weight norm by $10^{4.9}$. The curvature follows the hidden activation $\lVert h\rVert$, which rises by $10^{6.3}$: the square of this factor is $10^{12.6}$, close to the $10^{12.4}$ of the curvature, as equation (2) predicts. The recorded trace follows only one of the eight sequences in the batch. On the 10 fatal passes where it follows the sequence that dies, 9 show log$\lVert W_{1}\rVert$ increasing faster and faster from one chunk to the next. The growth is faster than exponential. H1 is confirmed. The training step at which each run dies, and the value of $\theta\lambda$ over the runs compared with the threshold of Proposition~\ref{prop:region}, are in Appendix~\ref{app:divergence}.

\begin{figure}[t]\centering\includegraphics[width=0.60\linewidth]{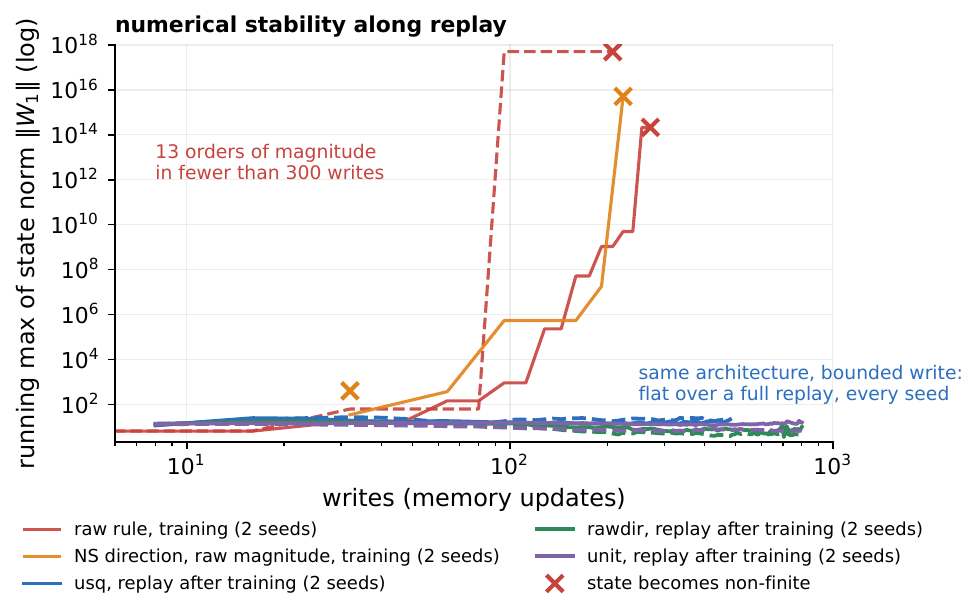}\caption{\textbf{The bound cuts the loop.} Running maximum of $\lVert W_1\rVert$ along the writes, two seeds per rule. Bounded rules (blue, green, purple): a replay of 800 writes after 10{,}000 training steps, flat over the whole replay. Unbounded rules: no run reaches 10{,}000 steps, so the figure follows them during their training, and all become non-finite in fewer than 300 writes. Red: raw rule at $\theta = 0.03$. Orange: the control that keeps the orthogonalised direction but restores the raw magnitude of the buffer, at $\theta = 0.08$, the first step scale where all its runs die (Section~\ref{sec:divergence}).}\label{fig:bound}\end{figure}

\paragraph{The bound cuts the loop.} Figure~\ref{fig:bound} compares, at the same step scale $\theta$ = 0.03, the raw rule and three bounded rules, unit, usq and rawdir. For the bounded rules, the curves are a replay of 800 writes after 10,000 training steps: all runs stay flat, for all seeds. At this step scale, no raw-rule run survives more than eight training steps; the figure therefore follows the two longest-lived runs during training, and both end non-finite. The question is whether the protection comes from the bound or from the orthogonalisation. A control separates the two: it keeps the orthogonalised direction but restores the raw magnitude of the buffer. The threshold rises by one rung, from 0.03 to a value between 0.05 and 0.08, but beyond it all runs still die: at $\theta$ = 0.08 and above, 10 out of 10, in fewer than seven training steps. Stability therefore comes from the bound on the size of the write, not from its direction. The bounded rules also still retain information (Appendix~\ref{app:divergence}). H1' is confirmed.

\subsection{Collapse: test of H2}\label{sec:collapse}

\begin{figure}[t]\centering\includegraphics[width=0.50\linewidth]{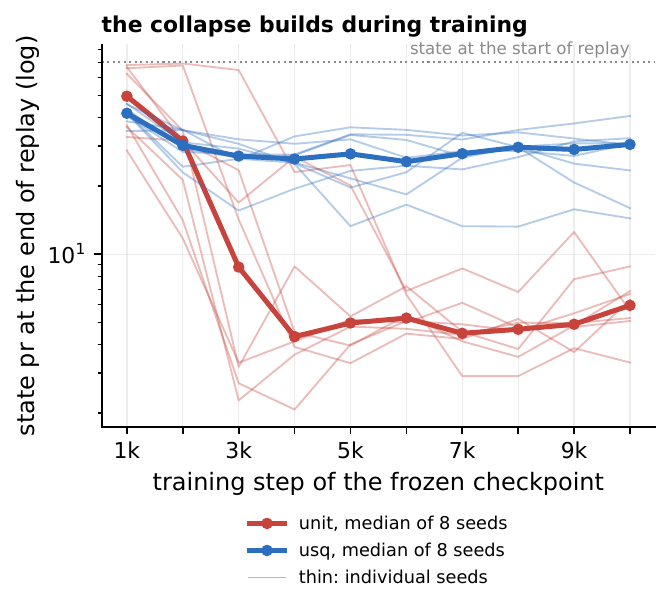}\caption{\textbf{Collapse is learned} (eight seeds per rule). Participation ratio of the state at the end of a replay of 480 writes, for the frozen checkpoints from 1{,}000 to 10{,}000 steps. Thick line: median; thin lines: seeds. Under unit, all eight seeds fall below 10. Under usq, six seeds out of eight stay above 20.}\label{fig:collapse}\end{figure}

\paragraph{Collapse is learned.} Figure~\ref{fig:collapse} follows the participation ratio of the state during training, for 8 seeds per rule. Each point is a frozen checkpoint, replayed on the same stream. Under the unit rule, the 8 seeds end below 10, with a median of 6. Under the usq rule, 6 seeds out of 8 stay above 20, with a median of 30; two erode to 14 and 16. The prediction loss does not distinguish the two rules: at 10,000 steps, on a held-out block, it is 0.651 for unit and 0.655 for usq, as a median over 8 seeds, with overlapping ranges. Collapse affects all seeds of the unit rule, and longer training does not repair it: at 30,000 steps, both unit seeds tested have been collapsed since training step 4,000, and the usq model slowly loses directions, from 30 to 13.

\begin{figure}[t]\centering\includegraphics[width=0.72\linewidth]{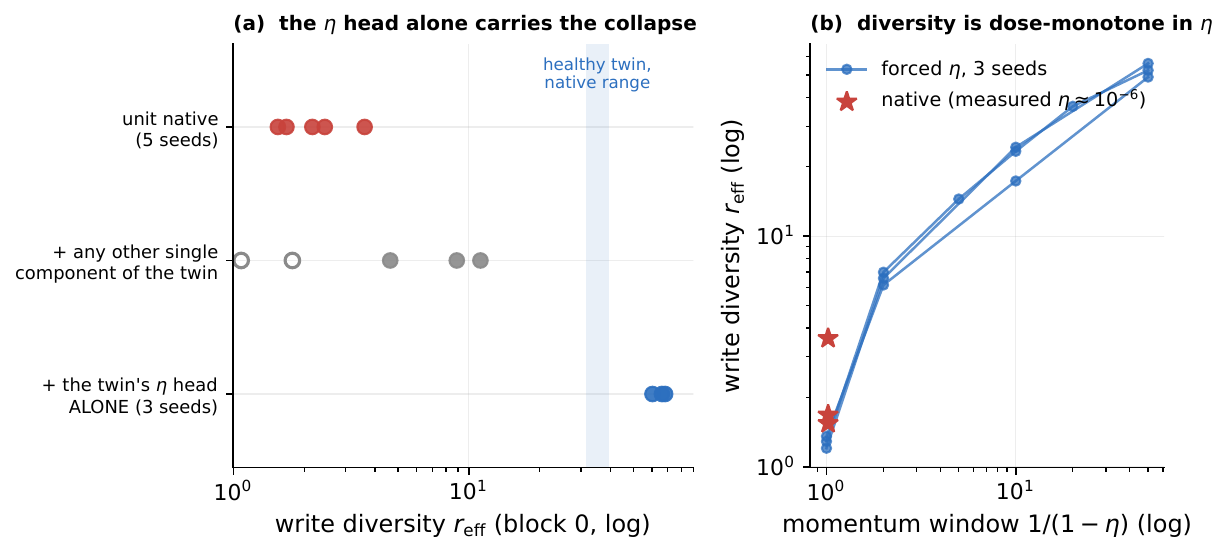}\caption{\textbf{The momentum carries the collapse.} \emph{(a)} Hybrids at replay: one component of the healthy usq twin is grafted into the collapsed unit memory, and the write diversity ($r_{\mathrm{eff}}$, participation ratio of the writes on the first clip, block 0) is measured; only the network that computes the momentum gate $\eta$ restores it. Blue band: native range of the usq twins. \emph{(b)} Dose: $\eta$ forced from 0 to 0.98 at replay, against the momentum window $1/(1-\eta)$.}\label{fig:interv}\end{figure}

\begin{figure}[t]\centering\includegraphics[width=0.80\linewidth]{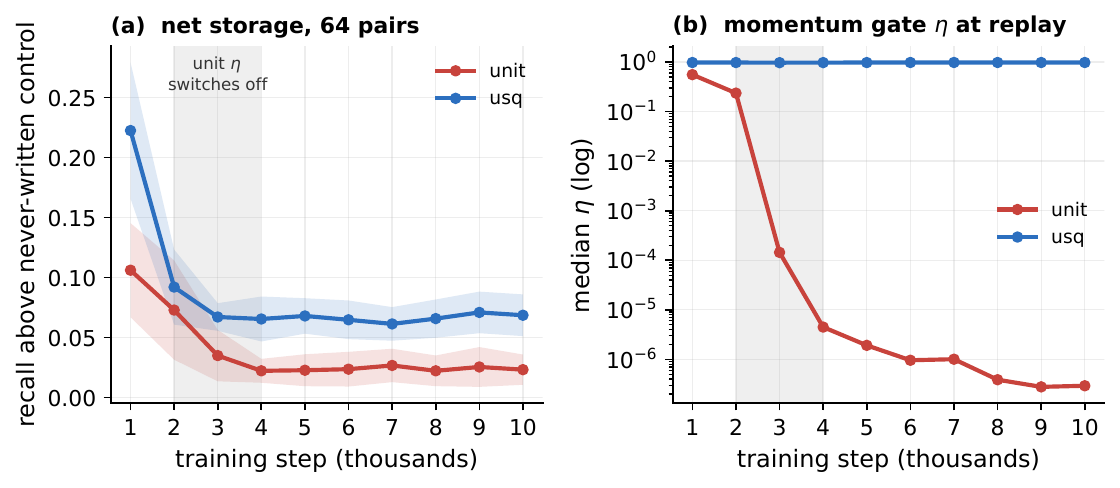}\caption{\textbf{Storage after a long stream} (8 seeds per rule, one point per thousand steps). \emph{(a)} Net recall of 64 random pairs written after a stream of 100 clips, minus that of a memory that received other pairs; bands: 95\,\% interval of the mean. \emph{(b)} Median of the momentum gate $\eta$ at replay. The grey zone marks the extinction of $\eta$ under unit, between 2{,}000 and 4{,}000 steps.}\label{fig:storage}\end{figure}

\paragraph{Collapse acts through the momentum.} Under unit, training switches off the momentum gate: on the first layer, its median falls below $10^{-3}$ by 4,000 steps (Figure~\ref{fig:storage}b); on both layers, below $10^{-3}$ by 6,000 steps, and it keeps falling. Under usq, it stays above 0.97. This correlation is not enough to establish the cause. We therefore build hybrids. We take a collapsed memory and its healthy twin: the model trained with the usq rule from the same seed, whose state is diverse. We freeze both. At replay, we replace a single component of the collapsed memory with that of the twin, and we measure the diversity of the writes (Figure~\ref{fig:interv}a). Only one replacement restores it: the network that computes $\eta$. On the three pairs of models, the participation ratio of the writes rises from a range of 1.5 to 3.6 to a range of 60 to 68. Five unit models without replacement give the baseline. Replacing the write rule, the projections, the initialisation or the other gates changes nothing. The effect is graded: forcing $\eta$ from 0 to 0.98 raises the diversity gradually (Figure~\ref{fig:interv}b). Restoring the diversity does not restore the usefulness: the retention gain of the hybrids becomes negative (Appendix~\ref{app:collapse}). H2 is confirmed.

\paragraph{On the community implementation.} The same phenomenon appears on the trained community model, within a single sequence of 1,152 writes: the participation ratio of the state is already between 1.6 and 10.1 after 28 writes, in all 36 cases, and ends below 3 in 35 cases out of 36, the last at 4.3 (three memory layers, four sequences, three seeds; figure in Appendix~\ref{app:collapse}). It does not act through the momentum: fixing $\eta$ throughout training does not prevent collapse (two seeds per value, Appendix~\ref{app:collapse}).

\subsection{What collapse costs}\label{sec:cost}

We now ask what collapse costs. The question is hard to answer at the level of the whole model, because the rest of the network has adapted to its collapsed memory. We must therefore measure what the memory can still store without going through the rest of the model. This is the storage test of Section 3.

Figure~\ref{fig:storage} gives the result on 8 seeds per rule, every thousand training steps. Early in training, both rules store a lot, and both lose storage until 2,000 steps. At 1,000 steps, usq stores twice as much as unit (0.22 versus 0.11 at 64 pairs); the gates are still far from their final values. At 2,000 steps, the gap has closed and is no longer significant (0.092 versus 0.073). Between 2,000 and 4,000 steps, the $\eta$ gate of unit, measured at replay on the first layer, falls from 0.24 to less than $10^{-5}$. Over the same steps, the storage of unit falls to a third, from 0.073 to 0.022. It then stays at a third of the storage of usq, at every checkpoint (two-sided Mann-Whitney test on the 8 per-seed values, p $\le$ 0.002 from 4,000 steps on). Part of the decrease is common to both rules: over the same interval, usq loses 30\%, unit 70\%. The drop specific to unit occurs at the moment its momentum switches off.

Two controls refine the result. On a fresh memory, with no prior stream, unit stores at least as much as usq: 0.134 versus 0.095 at 1,000 steps, 0.077 versus 0.024 at 2,000, and the two are equal from 4,000 steps on. The cost therefore appears only after a long stream: a collapsed memory still writes well when it has read nothing, but not after it has read a long stream. Resetting the momentum buffer to zero before writing the pairs does not change the gap: usq 0.078 against unit 0.024, instead of 0.076 against 0.024, at 10,000 steps (7 seeds). The gap therefore does not come from the content of the buffer accumulated during the stream.

\subsection{What each signal sees}\label{sec:signals}

Table 2 summarises the three signals. The prediction loss sees nothing: it stays flat during divergence (Figure~\ref{fig:loop}a), and it does not separate collapsed models from healthy models (Section 5.2, 0.651 versus 0.655). The participation ratio of the state is the measure that defines collapse; it costs one singular value decomposition per checkpoint, and the storage test shows that it signals a loss of storage.

\begin{table}[t]\centering\caption{\textbf{Failure and signal.} }\small\begin{tabular}{p{0.116\linewidth}p{0.174\linewidth}p{0.372\linewidth}p{0.198\linewidth}}\toprule
Failure & Prediction loss & Participation ratio of the state & Storage test\\
\midrule
Divergence & blind & non-finite state & not applicable\\
Collapse & blind & defines and signals it & measures its cost\\
\bottomrule\end{tabular}\end{table}

\section{Limitations and open questions}\label{sec:limits}

\paragraph{Scale.} The models have 0.5 million and 20 million parameters. Chunks go up to 128 tokens on the community implementation; larger-scale implementations use much larger ones. If an implementation sums such a chunk into a single write, that write can already be of high rank, with or without momentum (Section 3.4). Collapse would then not act through the momentum, but it could act through another channel, as on the community implementation. Testing this requires a larger model.

\paragraph{Budgets.} Training runs are short, 4,000 and 10,000 steps, and the losses are far from convergence. This does not affect the two phenomena. Divergence occurs in the first steps.

\paragraph{What the memory contributes.} On enwik8, the usq model does not beat the memory-free transformer (1.44 versus 1.33 nats per character over three seeds). On associative recall, the memory helps (Appendix~\ref{app:mqar}). Collapse could therefore be the sign that the model learns to bypass a module that the task does not need. The cost we measure is a storage cost, not a task cost.

\paragraph{Why usq keeps its momentum.} The two rules bound the writes in the same way. We do not know why training keeps $\eta$ with usq and switches it off with unit. The link between the size of the write and the buffer is not the reason (Appendix~\ref{app:collapse}).

\paragraph{The rule and our models.} Our models learn forgetting and the step freely, with no floor: forgetting drops below $10^{-5}$ on some tokens, and Lemma~\ref{lem:ball} taken literally then bounds almost nothing. Appendix~\ref{app:proofs} gives the measured gates and a variant of the lemma that only requires a cumulative forgetting per window.

\section{Conclusion}\label{sec:conclusion}

Test-time-training memories have an appeal: their cost stays fixed as the context grows. This fixed cost has value only if the memory still retains something, and the loss that trains the model does not say whether it does.

Three lessons for anyone who builds such a memory. Bound every write and keep a positive forgetting rate: stability comes from the size of the writes, not from their direction. Monitor the state rank, not the loss: a memory can keep a low and stable loss while its state concentrates on a few directions. Measure what the memory stores after a long stream: that is where collapse has a cost. Two questions remain open: why the usq rule keeps its momentum, and what collapse costs on a task learned by the model.

\section*{Reproducibility statement}
An anonymised repository, \url{https://github.com/255212321/titans-theory}, contains the reference deep test-time memory implementation studied here and self-contained simulations of its write diversity; one script regenerates each figure it produces. The testbed, the community-implementation experiments and the enwik8 evaluation are specified in Appendix~\ref{app:exp}, with the number of seeds of each experiment. Their code and cached latents will be released upon acceptance.

\section*{The use of large language models}
We used LLM-based coding and writing assistants throughout this project: implementing, running and debugging the experiment and analysis code, generating plots, checking derivations and locating related work. The authors reviewed and validated all AI-assisted code, text and mathematics, and take full responsibility for the final content of this paper.

\subsubsection*{Acknowledgments}
This work was carried out during the first author's research internship at A*STAR and the IPAL laboratory in Singapore. We especially thank Qianli Xu and Benoit Cottereau, who supervised this work, for their trust and their guidance throughout the internship, from the first experiments to the final version of this paper.

\bibliographystyle{iclr2027_conference}
\bibliography{references}

\appendix

\section{Proofs}\label{app:proofs}

This appendix proves the statements of the main text, states Corollary~\ref{cor:admissible} (cited in Section~\ref{sec:design}) and Lemma~\ref{lem:rms} (the typical size of the state under decorrelated writes), and adds a windowed variant of Lemma~\ref{lem:ball} with the measured gates it rests on.

\begin{proof}[Proof of Proposition~\ref{prop:region}]
Along the eigendirection of $H$ with eigenvalue $\lambda$, write
$(\delta_t, s_t)$ for the deviations of state and momentum from their
fixed point. Linearised around the fixed point, with the step
absorbed into the momentum variable, the recurrence reads
$s_t = \eta\, s_{t-1} - \theta\lambda\, \delta_{t-1}$ and
$\delta_t = (1-\alpha)\, \delta_{t-1} + s_t$; substituting the first
into the second gives
\[
\begin{pmatrix} \delta_t \\ s_t \end{pmatrix}
= A(\lambda)
\begin{pmatrix} \delta_{t-1} \\ s_{t-1} \end{pmatrix},
\qquad
A(\lambda) =
\begin{pmatrix} (1-\alpha) - \theta\lambda & \eta \\[2pt]
                -\theta\lambda & \eta \end{pmatrix},
\]
with trace
$T = (1-\alpha) + \eta - \theta\lambda$ and determinant
$D = \eta(1-\alpha)$. Both roots of $z^2 - Tz + D$ lie in the open
unit disk if and only if the Jury conditions \citep{jury1964} hold:
$|D| < 1$ and
$|T| < 1 + D$. The first is immediate, since
$\eta(1-\alpha) \in [0, 1)$ for $\eta \in [0,1)$,
$\alpha \in [0,1]$. The second splits into two inequalities:
$T < 1 + D$ reduces to $\theta\lambda > -\alpha(1-\eta)$, trivially
true for $\theta\lambda \ge 0$ except when both $\alpha=0$
and $\lambda=0$, where equality is marginal; and $T > -(1+D)$ reduces to
$\theta\lambda < (1-\alpha) + \eta + 1 + \eta(1-\alpha)
= (1+\eta)(2-\alpha)$.
\end{proof}

\begin{remark}[scope of the frozen-gate condition]
\label{rem:scope}
The exact region of Proposition~\ref{prop:region} is wider than the
classical threshold exactly when $\eta > \alpha/(2-\alpha)$.
Momentum enlarges the admissible step, the heavy-ball effect
\citep{polyak1964}, while forgetting alone narrows it. On the unit models of the testbed, the momentum gate falls below $10^{-3}$
(Section~\ref{sec:collapse}). With momentum all but extinguished,
$\eta < \alpha/(2-\alpha)$ for any appreciable forgetting, so that the
region there is \emph{narrower} than the classical one. And for
frozen gates and fixed curvature,
momentum and forgetting alone do not predict instability below this
boundary. The real iteration is neither frozen nor fixed. The
learned gates vary along the stream, making the linearised dynamics
a product of time-varying matrices, for which step-wise spectral
stability is neither necessary nor sufficient. Individually
stable but non-normal factors can amplify transiently, and a
switching sequence can chain those transients. Throughout the paper,
Proposition~\ref{prop:region} is therefore used as a diagnostic to
be tested experimentally, not as a certificate.
\end{remark}

\begin{proof}[Proof of Lemma~\ref{lem:ball}]
By the triangle inequality,
$\norm{W_t}_F \le (1-\alpha_t)\norm{W_{t-1}}_F + b
\le (1-\alpha)\norm{W_{t-1}}_F + b$; unrolling gives
$\norm{W_t}_F \le (1-\alpha)^t \norm{W_0}_F
+ b \sum_{s=0}^{t-1} (1-\alpha)^s
= (1-\alpha)^t \norm{W_0}_F + \tfrac{b}{\alpha}(1-(1-\alpha)^t)$,
a convex combination of $\norm{W_0}_F$ and $b/\alpha$, hence at most
their maximum. For attainment take $U_t \equiv b\,V$ with
$\norm{V}_F = 1$ and $\alpha_t \equiv \alpha$: the recurrence is
scalar along $V$ and converges to $(b/\alpha)V$.
\end{proof}

\begin{lemma}[typical size: decorrelated writes]
\label{lem:rms}
If moreover $\alpha_t \equiv \alpha$,
$\mathbb{E}\norm{U_t}_F^2 = b^2$, and the writes are pairwise
uncorrelated ($\mathbb{E}\langle U_s, U_t\rangle = 0$ for $s \ne t$,
$\mathbb{E}\langle W_0, U_t\rangle = 0$), then
\[
\mathbb{E}\norm{W_t}_F^2
\;\xrightarrow[\;t \to \infty\;]{}\;
\frac{b^2}{\alpha\,(2-\alpha)},
\qquad \text{an RMS size} \;\approx\; b/\sqrt{2\alpha}.
\]
\end{lemma}

The two regimes differ by $\sqrt{(2-\alpha)/\alpha}$, an order
of magnitude at the rates below. These are useful reference scales for examining write correlation
, not a universal two-sided interval. Under
the following assumptions, the state bound also bounds the
Gauss--Newton curvature.

\begin{proof}[Proof of Lemma~\ref{lem:rms}]
With $\alpha_t \equiv \alpha$ the recurrence unrolls to the
\emph{linear} combination
$W_t = (1-\alpha)^t W_0 + \sum_{s=1}^{t} (1-\alpha)^{t-s} U_s$ with
deterministic coefficients, so pairwise uncorrelatedness kills every
cross term in $\mathbb{E}\norm{W_t}_F^2$:
\[
\mathbb{E}\norm{W_t}_F^2
= (1-\alpha)^{2t}\norm{W_0}_F^2
+ b^2 \sum_{s=1}^{t} (1-\alpha)^{2(t-s)}
\;\xrightarrow[\;t \to \infty\;]{}\;
\frac{b^2}{1-(1-\alpha)^2} = \frac{b^2}{\alpha(2-\alpha)}.
\]
\end{proof}

\begin{corollary}[Gauss--Newton bound and surrogate margin]
\label{cor:admissible}
Let $\M_W(k) = W_2\, \sigma(W_1 k)$ with $\sigma$ differentiable and $L$-Lipschitz,
$\sigma(0) = 0$, keys $\norm{k_t} \le R$, and let both fast tensors
follow \eqref{eq:update} with $\norm{U_t}_F \le b$ and gates in
$\alpha_t \in [\alpha_-, \alpha_+] \subset (0, 1]$,
$0\le\eta_-\le\eta_t<1$. Write
$B = \max\{\norm{W_{1,0}}_F, \norm{W_{2,0}}_F, b/\alpha_-\}$. Then along
the trajectory each block curvature \eqref{eq:gn} satisfies
$\lambda \le 2 L^2 R^2 B^2$, and the joint Gauss--Newton curvature of
the coupled $(W_1, W_2)$ update satisfies
\[
\lambda_{\max}(H_{\mathrm{GN}})
= \lambda_{\max}\big(H^{(W_1)}\big) + \lambda_{\max}\big(H^{(W_2)}\big)
\le 4\, L^2 R^2 B^2 .
\]
For $B>0$, any fixed positive step
\[
\theta \;<\; \frac{(1+\eta_-)(2-\alpha_+)}{4\, L^2 R^2 B^2}
\]
therefore satisfies the quadratic-surrogate inequalities of
Proposition~\ref{prop:region} when its Hessian is replaced by the
current Gauss--Newton matrix. This bounds the step, not the memory. It
is not a stability certificate for the nonlinear update or for a
sequence of time-varying transitions, and boundedness of $W_t$ implies
neither contraction between nearby trajectories nor that any memory
content is retained.
\end{corollary}

\noindent The two bounds on $\alpha$ play different roles:
$\alpha_-$ bounds state accumulation, while $\alpha_+$ sets the
smallest frozen-step margin. The general restriction $\alpha_t\le1$
already supplies a conservative choice $\alpha_+=1$; a tighter upper
bound improves that margin.

The raw-write rule does not supply the assumptions of
Lemma~\ref{lem:ball}; this does not imply that all its trajectories
are unbounded. The corollary controls a Gauss--Newton surrogate, as in
Remark~\ref{rem:scope}, and does not include the residual Hessian or
the derivative of the nonlinear write map. On our testbed, $\sigma$
is SiLU ($L\le1.1$) and key normalisation gives $R=1$.

Substituting extrema observed during replay gives a positive surrogate
step margin for each usq model. The resulting $B$ is
set by the learned initialisation rather than $b/\alpha_-$. This is
a finite-replay calculation, not a design certificate when gate caps
or global forgetting bounds are absent. The majorant
$4L^2R^2B^2$ exceeds the measured joint Gauss--Newton curvature by
one to two orders of magnitude, and the learned steps can exceed the
corresponding conservative margin. The observed minimum momentum falls
to $\approx 10^{-10}$ on the unit models (whose median falls below $10^{-3}$,
Section~\ref{sec:collapse}) and stays at $0.38$--$0.82$ on the
usq models, further changing this margin.

\begin{proof}[Proof of Corollary~\ref{cor:admissible}]
Lemma~\ref{lem:ball} applied to each fast tensor gives
$\norm{W_{i,t}}_F \le B$ for $i \in \{1,2\}$ and all $t$. For the
readout block, $h = \sigma(W_1 k)$ with $\sigma(0) = 0$ and $\sigma$
$L$-Lipschitz coordinatewise gives
$\norm{h} \le L \norm{W_1 k} \le L\,\norm{W_1}_F\, R \le LRB$, so
$\lambda_{\max}(H^{(W_2)}) = 2\norm{h}^2 \le 2L^2R^2B^2$. For the
hidden block,
$\lambda_{\max}(H^{(W_1)})
\le 2\norm{k}^2 \norm{W_2\,\mathrm{diag}\,\sigma'}_2^2
\le 2 R^2 L^2 \norm{W_2}_F^2 \le 2L^2R^2B^2$. The coupled update moves
both tensors at once, so the joint Gauss--Newton proxy is $H_{\mathrm{GN}} = 2J^\top J$ with
$J = [\,J_1\;\; J_2\,]$ the Jacobian of the residual. Since
$J J^\top = J_1 J_1^\top + J_2 J_2^\top$ and $J_2 J_2^\top = \norm{h}^2 I$
is isotropic, its top eigenvalue adds to that of $J_1 J_1^\top$, so
$\lambda_{\max}(H_{\mathrm{GN}})
= \lambda_{\max}(H^{(W_1)}) + \lambda_{\max}(H^{(W_2)}) \le 4L^2R^2B^2$.
Any $\theta < (1+\eta)(2-\alpha)/(4L^2R^2B^2)$ therefore satisfies
$\theta\lambda < (1+\eta)(2-\alpha)$ for the joint curvature, which is
the upper stability inequality of the frozen quadratic surrogate in
Proposition~\ref{prop:region}. Positive forgetting supplies its lower
inequality. This argument bounds the proxy, not the residual Hessian
or the time-varying nonlinear transition.
\end{proof}

\paragraph{A windowed variant.} The learned forgetting of our models has no floor per token (Section~\ref{sec:limits}). The following variant replaces the per-token floor of Lemma~\ref{lem:ball} by a cumulative one.

\begin{lemma}[windowed variant of Lemma~\ref{lem:ball}]\label{lem:window}
Suppose $\lVert U_t\rVert_{F}$ $\le$ b and, on every window of N consecutive tokens, a cumulative forgetting 1 $-$ $\prod$(1 $-$ $\alpha _t$) $\ge$ c > 0. Then $\lVert W_t\rVert_{F}$ $\le$ $\lVert W_{0}\rVert_{F}$ + bN/c for all t.
\end{lemma}
\begin{proof}
The proof cuts the trajectory into windows and bounds the contribution of each window by bN, attenuated by a factor of at most 1 $-$ c per following window.
\end{proof}

On the testbed, we measured $\alpha _t$ token by token on a replay of 3,840 tokens, for the 16 models at 10,000 steps, and computed 1 $-$ $\prod$(1 $-$ $\alpha _t$) on all sliding windows of 1,000 tokens. Table 3 gives, per rule and per layer, the range over 8 seeds of the minimum per model. The worst case is c = 0.38 for usq and c = 0.17 for unit, on the first layer. With N = 1,000 and c = 0.38, the bound is $\lVert W_{0}\rVert_{F}$ + 2,600 b. It is not tighter than b/$\bar\alpha$ for an average forgetting $\bar\alpha$, since N/c $\ge$ 1/$\bar\alpha$. Its interest is that it requires no floor per token, whereas $\alpha _t$ drops below $10^{-5}$ on some tokens.

\begin{table}[t]\centering\caption{\textbf{Gates measured per token, models at 10,000 steps, replay of 3,840 tokens.} Range over 8 seeds, median in parentheses. $c_{1000}$: minimum, for the model, of the cumulative forgetting 1 $-$ $\prod$(1 $-$ $\alpha _t$) over a window of 1,000 tokens.}\small\begin{tabular}{lllll}\toprule
Rule, layer & median $\alpha _t$ ($\times10^{-3}$) & minimum $c_{1000}$ & median $\theta _t$ & maximum $\theta _t$\\
\midrule
usq, layer 1 & 0.6 to 2.0 (1.4) & 0.38 to 0.85 (0.72) & 0.03 to 0.07 (0.04) & 0.17 to 0.46\\
usq, layer 2 & 1.1 to 2.7 (2.1) & 0.55 to 0.92 (0.86) & 0.004 to 0.05 (0.02) & 0.16 to 0.94\\
unit, layer 1 & 0.1 to 1.7 (0.7) & 0.17 to 0.87 (0.38) & 0.08 to 0.40 (0.18) & 0.41 to 0.96\\
unit, layer 2 & 0.6 to 2.3 (1.2) & 0.29 to 0.86 (0.70) & 0.000 to 0.16 (0.02) & 0.40 to 0.71\\
\bottomrule\end{tabular}\end{table}

\section{Divergence, details}\label{app:divergence}

\begin{figure}[t]\centering\includegraphics[width=0.6\linewidth]{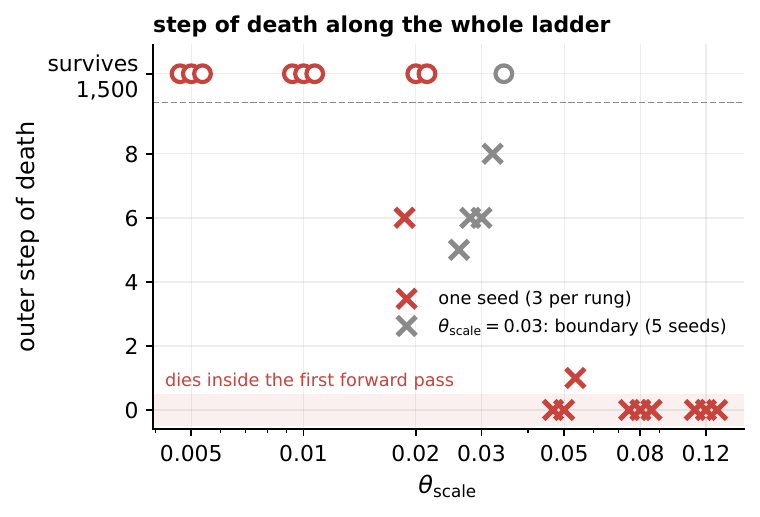}\caption{\textbf{Death step per rung} (raw rule): 0 of 3 at $\theta \le 0.01$; 1 of 3 at 0.02; 4 of 5 at 0.03; 9 of 9 at $\theta \ge 0.05$, all within the first two passes.}\label{fig:death}\end{figure}

\paragraph{Death step per rung.} The step ladder of Section~\ref{sec:divergence} trains the raw rule for 1{,}500 steps at seven step scales, three seeds each and five at 0.03. The control of Section~\ref{sec:divergence} that keeps the orthogonalised direction and restores the raw magnitude was run on the same ladder; its ten runs at $\theta \ge 0.08$ all die within seven steps. Table~\ref{tab:death} and Figure~\ref{fig:death} give the training step at which each run becomes non-finite.

\begin{table}[h]\centering\small\caption{\textbf{Death step of the raw rule per step scale.} A run dies when its memory state becomes non-finite; the step is the outer training step of the fatal forward pass.}\label{tab:death}
\begin{tabular}{lccl}\toprule
step scale $\theta$ & runs & deaths & death steps \\ \midrule
0.005 & 3 & 0 & none in 1{,}500 steps \\
0.01 & 3 & 0 & none in 1{,}500 steps \\
0.02 & 3 & 1 & 6 \\
0.03 & 5 & 4 & 5, 6, 6, 8 \\
0.05 & 3 & 3 & 0 or 1 \\
0.08 & 3 & 3 & 0 or 1 \\
0.12 & 3 & 3 & 0 or 1 \\ \bottomrule
\end{tabular}\end{table}

\begin{figure}[t]\centering\includegraphics[width=0.6\linewidth]{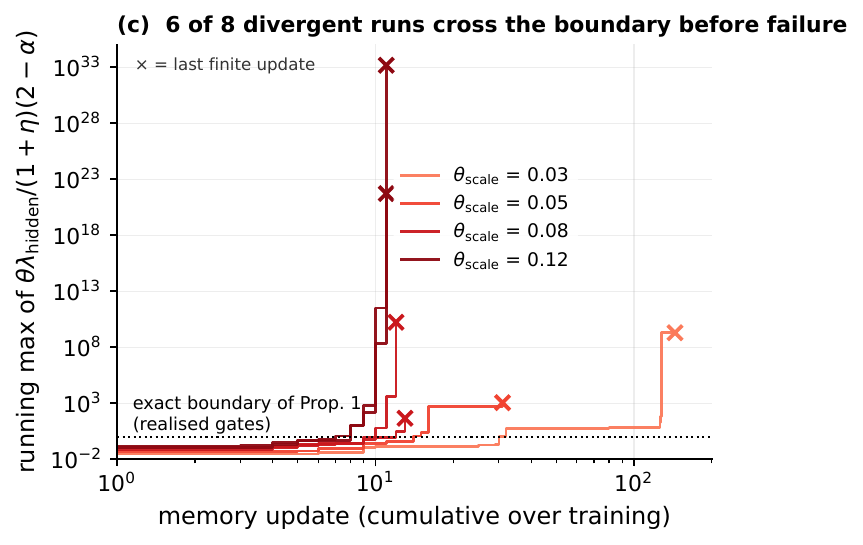}\caption{\textbf{The diagnostic $\theta\lambda$ along the runs.} Six of eight diverging runs cross the boundary of Proposition~\ref{prop:region} before dying; two die below it (maximal ratio 0.38 and 0.51). The diagnostic accompanies the death, it does not predict it.}\label{fig:blind}\end{figure}

\paragraph{The quadratic diagnostic along the runs.} Figure~\ref{fig:blind} follows the ratio $\theta\lambda_{\max}/\big((1+\eta)(2-\alpha)\big)$ of Proposition~\ref{prop:region}, evaluated with the measured gates and the Gauss--Newton curvature, along eight of the diverging runs. Six cross the boundary before dying; two die below it (maximal ratio 0.38 and 0.51). The diagnostic accompanies death, it does not predict it.

\paragraph{The retention probe.} This is the evaluation measure of the testbed during training. We show the model a short block of video, then a long passage of other videos, then the same block, and we measure its prediction error on this second presentation. To isolate what the memory has kept, we compare two streams that differ only at the start: one opens on the block, the other on an unrelated block. The gap between the two losses at the second presentation is the retention gain $\Delta$. It measures what the memory carried across the passage. A positive $\Delta$ means that the memory helped. The passage lasts 24 clips, and the attention window is 20 tokens, so only the memory can link the two presentations (Figure~\ref{fig:protocol}). The probe sees divergence, since a non-finite memory carries nothing. It does not see collapse: unit and usq keep a gain of the same order, 0.45 versus 0.55 on average over 8 seeds, with overlapping ranges.

\begin{figure}[t]\centering\includegraphics[width=0.42\linewidth]{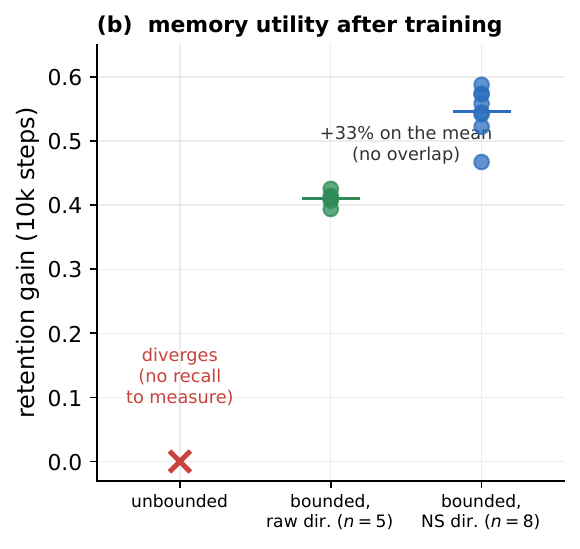}\caption{\textbf{Retention gain of the bounded rules} (eight seeds). Bounded raw direction $0.41 \pm 0.01$ (5 seeds); bounded NS direction $0.55 \pm 0.04$ (8 seeds); no overlap. The unbounded rule diverges.}\label{fig:retention}\end{figure}

\paragraph{Retention of the bounded rules.} Figure~\ref{fig:retention} gives the retention gain for the two bounded rules that differ by their direction: $0.41 \pm 0.01$ over five seeds for the bounded raw direction (rawdir), $0.55 \pm 0.04$ over eight seeds for the usq rule, without overlap ($p = 0.002$, two-sided Mann-Whitney). Both retain; the orthogonalised direction retains more.

\paragraph{The bounded raw direction, replayed with its training rule.} In the first version of this paper, the green curves of Figure~\ref{fig:bound} replayed these weights with the orthogonalised direction, through a script error. Replayed with their training rule, the two models stay flat: $\lVert W_{1}\rVert$ stays between 3.5 and 17.6 over 800 writes. Their state, on the other hand, concentrates: its participation ratio falls from 68 to 2.4 and 3.1, and that of each write is about 2. Under the orthogonalised direction, the same weights gave 44 and 43. This model nevertheless keeps a retention gain of 0.41 $\pm$ 0.01 (measured during training, with the right rule). Two lessons. The participation ratio measures the spectrum, not only the rank: a sum of gradients dominated by one direction has a high rank and a low participation ratio. And the retention gain, measured through the whole model, does not follow the participation ratio of the state: the probe above does not separate unit from usq.

\section{Collapse, details}\label{app:collapse}

\paragraph{The community implementation.} The 36 cases are 3 memory layers $\times$ 4 sequences $\times$ 3 seeds. The first layer of each memory is a 128 $\times$ 128 matrix, as on the testbed. The starting participation ratio of the state is not reported for this implementation: the first reading of our probe came from an untrained template matrix of the library, not from the learned initial state, so the figure starts at the second reading, 28 writes into the sequence. Original rule: 35 cases end below 3 and the last one at 4.3; seed 2 ends at 1.00 in all 12 of its cases. $\psi$c retraining: the fall is slowed, not prevented. The medians per seed end at 6.5, 9.3 and 9.0. This is about eight times the baseline. One layer of seed 0 keeps a participation ratio of 86 to 93 on three sequences out of four. At the other extreme, 3 cases out of 36 extinguish: after 134 to 238 non-zero writes, the state becomes exactly zero, its participation ratio is no longer defined, and all subsequent writes are zero. Zero is a fixed point of the rule: when both matrices are zero, the output of the memory and its gradients are too, since $\sigma$(0) = 0. The state gets there through forgetting: the $\alpha$ gate is strong on this implementation (median 0.54 to 0.79 per chunk, Appendix~\ref{app:external}), and writes that are too small no longer compensate for the decay. The figure excludes these 3 cases from the median from their extinction onwards.

\begin{figure}[t]\centering\includegraphics[width=0.6\linewidth]{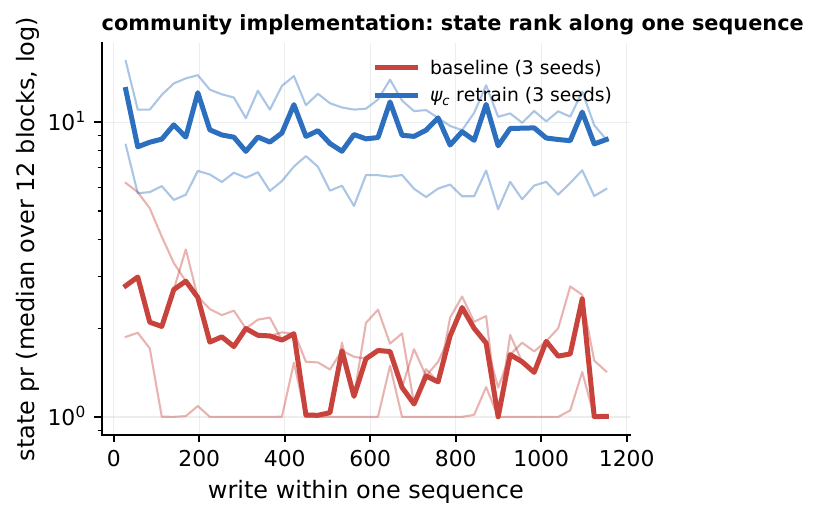}\caption{\textbf{Community implementation.} Median participation ratio of the state over 12 blocks, along a sequence of 1{,}152 writes, three seeds. Baseline: towards 1. The curves start at the second reading, 28 writes in; the first reading of the probe was an untrained template matrix, not the learned state. usq retraining: towards 9; its 3 extinct cases (zero state, 134 to 238 nonzero writes) leave the median at their extinction.}\label{fig:community}\end{figure}

\paragraph{The geometry is repaired, not the function.} We measured the retention gain of the hybrids with no distractor block between the two presentations (distance zero), on two seeds. For the collapsed unit memory it is $+0.18$ and $+0.25$. After the momentum head is replaced, it falls to $-0.72$ and $-0.87$ (momentum forced constant) and to $-0.71$ and $-0.84$ (graft of the usq head), against $+0.38$ to $+0.53$ for the healthy usq twin. The writes are diverse again, but the rest of the network, adapted to the collapsed writes, no longer reads them: the repaired memory carries no usable content.

\paragraph{Frozen momentum on the community implementation.} Two seeds per value ($\eta$ pinned at 0.5 and at 0.9 for the whole of training): the collapse persists. We make no claim about forgetting on this implementation.

\paragraph{A hypothesis on $\psi _c$, tested and rejected.} Under usq, the size of a write grows with the size of the buffer, hence with $\eta$. Extinguishing $\eta$ would reduce the writes, and training would suffer from it: this is what would keep $\eta$ active. We retrained the usq model with this link between $\eta$ and the size of the write cut from the gradient, in two variants, on 8 seeds each. The $\eta$ gate stays active on 16 seeds out of 16, with a median of 0.99, as for the normal usq model. The participation ratio of the state (26 to 35) and the retention gain (+0.55 and +0.54, against +0.56) are unchanged. This link is therefore not what keeps $\eta$ active. The mechanism remains open.

\begin{figure}[t]\centering\includegraphics[width=0.42\linewidth]{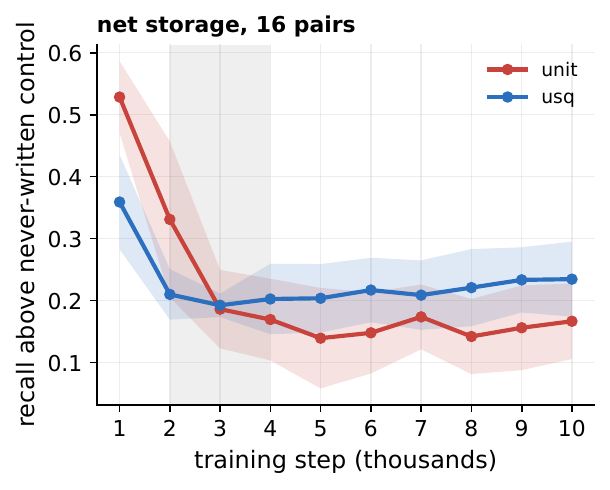}\caption{\textbf{Storage with 16 pairs.} Same protocol as Figure~\ref{fig:storage} with 16 pairs: unit above at 1{,}000 steps, equality at 3{,}000 steps, usq above afterwards without stable significance. The significance reported in Section~\ref{sec:cost} holds with 64 pairs; with 16 pairs the gap is not stably significant.}\label{fig:storage16}\end{figure}

\paragraph{Storage with 16 pairs.} Figure~\ref{fig:storage16} repeats the storage test of Section~\ref{sec:cost} with 16 pairs instead of 64.

\section{The community implementation on enwik8}\label{app:external}

This appendix expands the community-implementation results of Section~\ref{sec:collapse} and gives the controlled evaluation cited in Section~\ref{sec:limits}.

\paragraph{A different gate regime.} The community model retains moderate momentum, with a median of $0.32$--$0.52$ per chunk, and forgets strongly, with a median $\alpha$ of $0.54$--$0.79$ per chunk. Strong forgetting accompanies near-rank-one writes. The concentration persists when the outer learning rate is halved ($\mathrm{pr}\approx1.5$). At twice the rate, 8 of 12 blocks become non-finite and the remaining blocks have low participation. Retraining with the usq rule slows the fall of the participation ratio without preventing it (Appendix~\ref{app:collapse}); the measured gates change little.

\paragraph{Write normalisation.} Across three seeds for removal of the spectral normalisation of surprises, one extinguishes its memory (zero writes and a zero state within a tenth of the sequence), one becomes non-finite at $8\times$ the training horizon, and one is already non-finite at the training horizon. These outcomes show sensitivity to write normalisation; the mixed extinction/divergence result does not isolate a single mechanism.

\paragraph{Controlled evaluation.} The figures of an earlier version came from the validations during training, on a single sequence, and the models did not have the same learning rate. We redid the evaluation. Three models, at the same rate 2$\cdot10^{-4}$, three seeds each: the reference model, whose memory collapses; the same model retrained with the usq rule; a memory-free transformer. All are evaluated on the same 64 sequences of 512 characters. Loss in nats per character, seeds 0 / 1 / 2:

\begin{table}[t]\centering\small\begin{tabular}{lll}\toprule
Manipulation & Reference model & usq model\\
\midrule
none & 2.52 / 2.36 / 2.39 & 1.43 / 1.53 / 1.35\\
writes cut & identical to within 0.004 & identical to within 0.002\\
reading cut & 3.13 / 3.21 / 2.62 & 1.44 / 1.67 / 1.41\\
\bottomrule\end{tabular}\end{table}

The memory-free transformer obtains 1.33 on the three seeds. Cutting the writes changes neither of the two models: the gap does not come from what the memory writes at test time. Cutting the reading degrades both: the network uses the memory, but as a fixed layer learned during training. The usq model does not beat the memory-free transformer.

\section{Single-query associative recall}
\label{app:mqar}

The main prediction experiments do not show a consistent benefit from
memory, leaving open whether reduced use is a rational response to
the task. A separate associative-recall model, in the style of
\citet{arora2023zoology}, tests whether the same family of write rules
can help when causal attention sees only its own segment. This is an
additional functional test, not a demonstration that collapse is
harmful in the original models.

\paragraph{Task.} We use the associative-recall generator of
\texttt{titans.membench}: $k$ key--value pairs (key and value vocabularies of
$16$) over $2k$ positions, then a \textsc{query} token and a probe key; the
model emits the matching value at the last position, the only position scored.
With segment size $8$, the final segment exposes only about three pairs, so at
$k = 16$ thirteen of sixteen queries require the memory and a memory-free model
has an approximate reference accuracy of $3/16$ seen plus chance on the rest ($\approx 0.24$); chance is
$1/16 = 0.0625$. At $k = 8$ more pairs fall inside the last segment, so the
corresponding local-attention reference is higher.

\paragraph{Model, arms, training.} A two-layer \texttt{RecallModel} (dimension
$64$, one head, segment size $8$) carrying the gated neural memory studied here.
Three arms: the memory-free control (\emph{nomem}, the step forced to $0$ so the
memory never writes) and two memory arms, the orthogonalised rule
(\emph{unit}) and the same rule coupled to the buffer size by $\psi_c$ (\emph{usq}). Each
arm trains for $10{,}000$ steps (Adam, batch $64$, outer rate $10^{-3}$), three
seeds, scored by last-position accuracy.

\paragraph{Result.} Both memory arms beat the memory-free control at both
lengths (median over three seeds):

\begin{center}
\begin{tabular}{lcccc}
\hline
$k$ & control (nomem) & unit & usq & chance \\
\hline
$8$  & $0.460$ & $0.576$ & $0.569$ & $0.0625$ \\
$16$ & $0.262$ & $0.356$ & $0.345$ & $0.0625$ \\
\hline
\end{tabular}
\end{center}

The control scores $0.262$ at $k=16$, close to the approximate
local-attention reference of $0.24$. Both writing arms improve on it
by $0.08$--$0.12$ across the tested lengths. The difference between
\emph{unit} and \emph{usq} is smaller than their seed variation, so
this experiment does not establish an advantage for either rule.
One randomly selected final query can test retention of multiple
associations; scoring one answer is not, by itself, a reason to
dismiss the result.

\paragraph{Measured gates.} On the 12 blocks (3 seeds, 2 rules, 2 blocks), the participation ratio of the state lies between 5 and 24 at the start of a sequence and between 1 and 9 at its end, for both rules. The momentum gate stays active (medians 0.46 for unit and 0.73 for usq). Forgetting is strong (medians 0.58 and 0.39 per write). Two blocks concentrate with almost zero forgetting and $\eta$ > 0.9; one block has $\eta$ $\approx$ 0.008. On this task, forcing the momentum was not tested.

\section{Experimental details}
\label{app:exp}

\textbf{Community implementation.} The open-source
implementation of \citet{wang2025titanspytorch} is evaluated on
byte-level language modelling with enwik8. Architecture, identical
across memory arms: model dimension 384, depth 8, segment length 32,
sliding-window attention; 4 persistent and 4 long-term memory
tokens; neural memories at layers $(2,4,6)$, each a depth-4 MLP whose
first layer is $128 \times 128$, written from 4-token chunks with batched application
every 128 tokens; qk-RMSNorm on the write projections; first-order
momentum; per-parameter adaptive step with maximum inner rate
$0.1$; spectral normalisation of surprises on (off in the ablation
arm); weight residual between consecutive memories. The propositions of
Section~\ref{sec:loop} and Appendix~\ref{app:proofs} are stated for the
two-layer memory of \S\ref{sec:setting}; here each memory is a depth-4
MLP with additional implementation details. The generic bounded-write
lemma applies wherever its recurrence and assumptions hold, but the
two-layer curvature constants and scalar-step stability region are not
certificates for this architecture.
Memory arms have 20{,}291{,}414 parameters; the memory-free control removes the
memory layers and the long-term tokens (17{,}825{,}640). The control is smaller, and the comparison is not parameter-
or compute-matched. Its better loss remains a useful baseline, but
does not by itself identify the effect of memory geometry. Training: 512-token windows, batch 1 with 4-step
gradient accumulation, AdoptAtan2 (ADOPT \citep{taniguchi2024adopt} with the
atan2-stabilised update), outer rate $2\times 10^{-4}$
($1\times 10^{-4}$ / $4\times 10^{-4}$ in the sweep arms), 4{,}000
steps, checkpoints every 1{,}000. The usq retraining multiplies
each Newton--Schulz output by $\psi_c$ evaluated at the write's
norm \emph{before} orthogonalisation, with $c$ auto-calibrated per
weight shape, an exponential moving average (0.9) of the median
pre-orthogonalisation norm, frozen after 50 update calls, and
leaves the implementation's spectral normalisation and its $0.1$
cap on the inner rate in place. The frozen-$\eta$ arms replace the
momentum head's output by a constant for the whole of training
(weights zeroed, bias set to $\operatorname{logit}\eta$, both
frozen; we verify post-hoc that the optimiser never moved them).
Seed splits worth stating: the write-normalisation removal
extinguishes on one seed and is non-finite on two; the frozen-$\eta$
arms are two seeds each; the three memory-free seeds agree to
within 0.01 nats per character.

\begin{center}
\small
\begin{tabular}{llll}
\hline
arm & change vs.\ baseline & seeds & used in \\
\hline
baseline & community implementation as configured & 3 & Fig.~\ref{fig:community} \\
usq retraining & write coupled to the buffer size by $\psi_c$ & 3 & Fig.~\ref{fig:community} \\
LR sweep & outer rate halved / doubled & $2\times 2$ & Appendix~\ref{app:external} \\
no write-norm & surprise normalisation removed & 3 & Appendix~\ref{app:external} \\
memory-free & memory layers and tokens removed & 3 & Appendix~\ref{app:external} \\
frozen $\eta$ & momentum head pinned (0.5 / 0.9) & 2 each & Appendix~\ref{app:collapse} \\
\hline
\end{tabular}
\end{center}

Evaluation: loss in nats per character on 64 fixed validation windows of 512 characters, identical for every model (Appendix~\ref{app:external}). Gates are measured by hooking the
three gate heads during a real forward pass on validation text and
reporting per-block medians over all chunk-gate values.

\begin{figure}[t]\centering\includegraphics[width=0.9\linewidth]{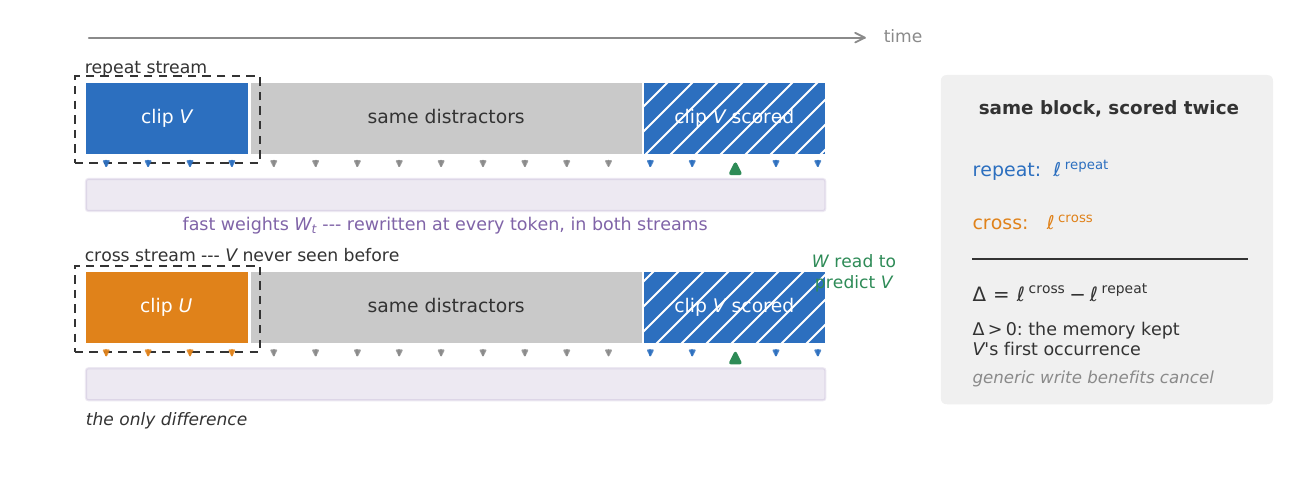}\caption{\textbf{The retention protocol.} Two streams identical except for the first block; the loss gap on the return of the element is what the memory kept.}\label{fig:protocol}\end{figure}

\textbf{Testbed.} A compact video world model on EgoLife
\citep{egolife2025} egocentric video (256-frame clips) compressed to a
128-dimensional PCA latent stream, a clip (block) being
64 latents: depth-2 model,
model dimension 128, segment length 8, prediction horizon 24.
Raw-rule runs: the Titans-style recurrence of \eqref{eq:update}
with $U_t=\theta_tS_t$ and orthogonalisation off, 1{,}500 steps, batch 8, step-scale ladder (seven scales, three seeds each, five at 0.03),
$\alpha_{\mathrm{init}} = 0.002$, $\eta_{\mathrm{init}} = 0.995$.
The unit and usq models of Section~\ref{sec:collapse} train for 10{,}000 steps
(30{,}000 for the long check), eight seeds per rule; the hybrid and dose interventions
run at replay time on frozen models. The retention probe is that of
Figure~\ref{fig:protocol}, with distractor gaps counted in blocks
and a memory-off rescoring as a within-model ablation. Table~\ref{tab:seeds-testbed} lists the testbed experiments and their seeds.

\begin{table}[h]\centering\footnotesize\caption{\textbf{Testbed experiments and seeds.}}\label{tab:seeds-testbed}
\begin{tabular}{p{0.25\linewidth}p{0.19\linewidth}p{0.19\linewidth}p{0.23\linewidth}}\toprule
experiment & rule(s) & seeds or runs & used in \\ \midrule
step ladder, 1{,}500 steps & raw & 3 per scale, 5 at 0.03 & Figure~\ref{fig:loop}, Table~\ref{tab:death} \\
restored-magnitude control & orthogonalised direction, raw size & 10 runs at $\theta \ge 0.08$ & Section~\ref{sec:divergence}, Figure~\ref{fig:bound} \\
training 10{,}000 steps & unit, usq & 8 each & Figures~\ref{fig:collapse}, \ref{fig:storage}, Table~3 \\
replay of 800 writes & unit, usq, rawdir & 2 each & Figure~\ref{fig:bound} \\
retention of rawdir & rawdir & 5 & Figure~\ref{fig:retention} \\
long check, 30{,}000 steps & unit, usq & 2 and 1 & Section~\ref{sec:collapse} \\
hybrids and dose & unit with usq components & 3 pairs, 5 unit references & Figure~\ref{fig:interv} \\
$\eta$-size link cut & usq, two variants & 8 each & Appendix~\ref{app:collapse} \\
fresh-memory and reset-buffer controls & unit, usq & 8 and 7 & Section~\ref{sec:cost} \\
\bottomrule\end{tabular}\end{table}

\section{Additional related work}
\label{app:rw}
We surveyed the 309 works citing
Titans at the time of writing, of which 267 full texts were read;
we did not identify a general guarantee for the full deep, gated
iteration studied here. This survey is not an exhaustive proof of
absence, and our own guarantees cover the narrower settings stated
in the propositions and lemmas. \citet{wang2025ttr} unify the fast-weight family as test-time
regression over an associative memory, the reading under which
our retention probe and storage test are the natural evaluation.
Rank collapse is documented for other objects trained by gradient
descent. Token representations in pure attention stacks lose rank
doubly exponentially with depth \citep{dong2021rank}, and
contrastive self-supervised embeddings collapse dimensionally
\citep{jing2022dimensional}. Both concern the representations of a
fixed network; here the collapsing object is a fast weight matrix
written at test time, and the driver is what the outer loop learns
to feed the write rule.

A related phenomenon is loss of plasticity in networks trained online,
where effective rank can fall and units become inactive
\citep{kumar2021implicit, lyle2023plasticity, dohare2024plasticity}.
Our measurements concern fast weights whose write dynamics depend on
outer-trained gates. This suggests a connection, but does not establish
the same mechanism or a corresponding loss of functional capacity.
Differentiable external-memory systems also motivate the alternative
explanation that a model learns to bypass memory when the task does
not require it \citep{graves2014ntm, graves2016dnc}.

\end{document}